\documentclass[10pt,conference]{IEEEtran}
\usepackage{amsmath,booktabs,array,graphicx,url}
\usepackage{tikz}
\usepackage{float}
\floatstyle{ruled}
\newfloat{algorithm}{tbp}{loa}
\floatname{algorithm}{Algorithm}
\newcounter{algstep}
\begin{document}
\title{M-Claw: Synthesizing High-Quality Multilingual Instruction Data through Expert-Guided Multi-Agent Collaboration}
\author{\IEEEauthorblockN{Yilun Liu, Lingqi Miao, Shimin Tao, Li Zhang, Chenxin Liu, Haofeng Li,\\
Yuanze Gong, Miao Zhang, Chen Liu, Xiaojun Meng, Liqun Deng, Daimeng Wei}
\IEEEauthorblockA{Huawei, China}
\IEEEauthorblockA{liuyilun3@huawei.com}}
\maketitle
\begin{abstract}
Multilingual instruction tuning teaches large language models (LLMs) to follow requests in different languages. Because expert curation is costly, existing methods synthesize instruction data by machine-translating examples or generating new ones with an LLM. However, synthesis poses two quality challenges. (1) Each instruction must make sense in the target language, and its answer must be correct and appropriate to the local context. (2) A dataset must cover a broad range of tasks and domains, yet generation can repeat the same task across languages. A single LLM can struggle to simultaneously inspect individual answers and tracking what the dataset still needs, while in a fixed data cleaning pipeline, findings from later stages cannot guide another edit or a new round of task generation. To address these challenges, we propose M-Claw, a four-agent framework that follows the workflow of language experts to synthesize high-quality multilingual instruction data from seed instructions. For sample-level quality, a Quality Controller flags defects, including localization errors, and an Optimizer revises the generated draft for reinspection. For dataset-level coverage, a Planner identifies missing tasks in each language and a Generalizer writes new examples. The four-roles collaborate with each other with feedback loops. In a blind evaluation by ten language experts, M-Claw's mean data quality score was up to 8.0\% higher than those of representative human-curated and LLM-synthesized instruction datasets. The resulting dataset of 27,000 examples in nine languages achieves a domain comprehensiveness score of 89.79\%, compared with 58.30\% for direct generation. Furthermore, the model trained on M-Claw data achieves the best overall scores for multilingual instruction following, dialogue and cultural understanding.
\end{abstract}
\begin{figure}[!t]
\centering
\includegraphics[width=.95\columnwidth]{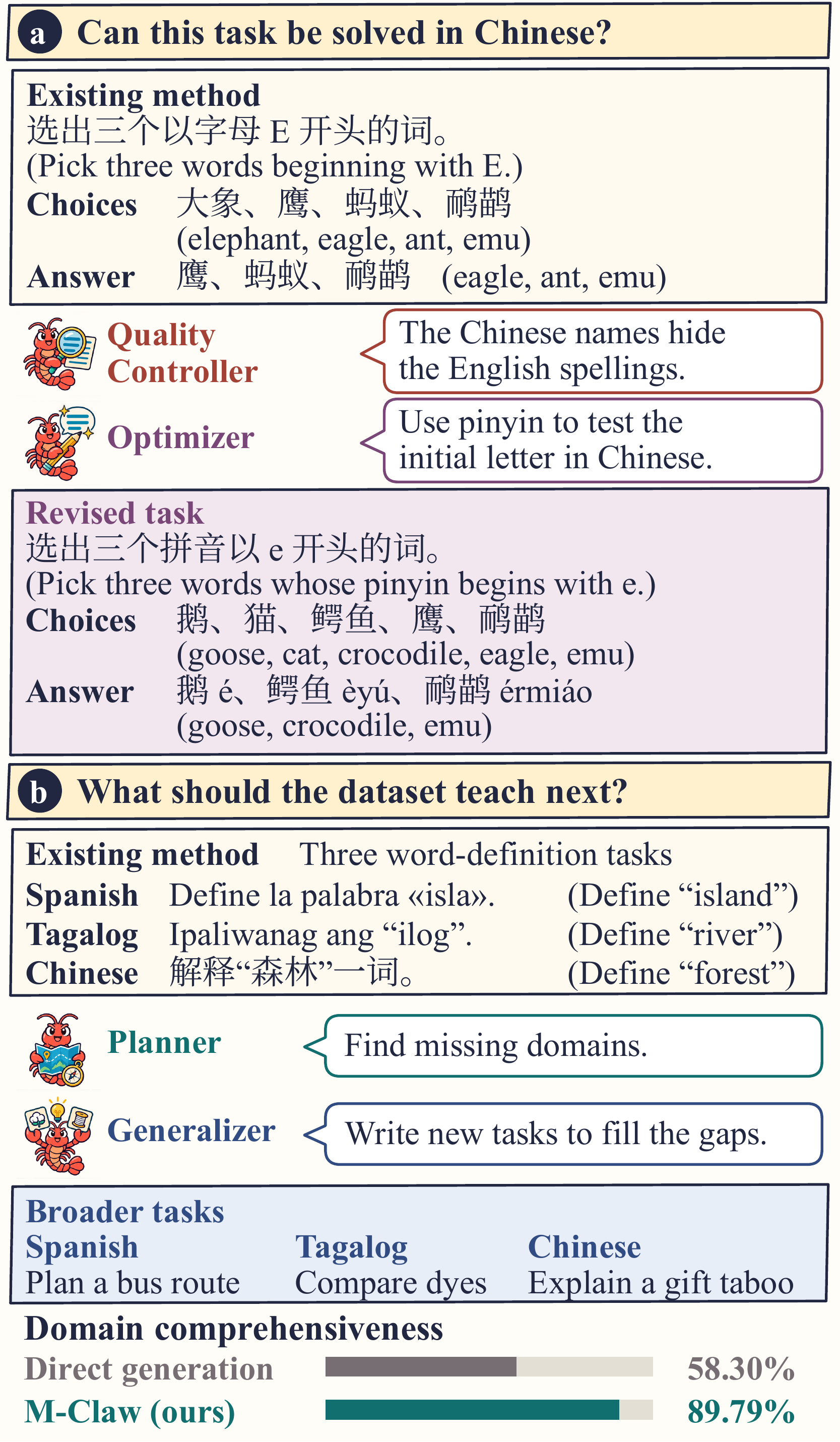}
\caption{Two challenges in multilingual instruction synthesis are sample-level quality and broad dataset-level coverage. A spelling task loses meaning in translation (a), while repeated vocabulary tasks leave domains uncovered (b).}
\label{fig:motivation}
\end{figure}
\begin{table*}[!t]
\centering\small
\caption{Examples of quality issues in multilingual training datasets.}\label{tab:cases}
\newcommand{\caseoriginal}[1]{\raisebox{\dimexpr\ht\strutbox-\height\relax}{\includegraphics[page=#1,width=\linewidth]{figures/table1_originals.pdf}}}
\newcommand{\casegloss}[1]{\par\emph{(#1)}}
\setlength{\tabcolsep}{3pt}
\begin{tabular*}{\linewidth}{@{\extracolsep{\fill}}>{\raggedright\arraybackslash}p{.12\linewidth}>{\raggedright\arraybackslash}p{.27\linewidth}>{\raggedright\arraybackslash}p{.28\linewidth}>{\raggedright\arraybackslash}p{.23\linewidth}r@{}}
\toprule
Dataset & Instruction & Response & Issues & Score\\\midrule
Alpaca-M~\cite{bactrian,alpaca}\newline Malay
& \ldots{} kenal pasti semua kata kerja.
\casegloss{\ldots{} identify all the verbs.}
\par\textit{Input:} \ldots{} \textbf{pergi} ke kedai dan \textbf{membeli} \ldots{}
\casegloss{\ldots{} go to the shop and buy \ldots{}}
& Kata kerja dalam ayat yang diberikan ialah ``\textbf{am going}'' dan ``\textbf{buying}''.
\casegloss{The verbs in the given sentence are ``am going'' and ``buying''.}
& The task asks for verbs from the Malay sentence. The answer gives English expressions in place of \emph{pergi} and \emph{membeli}.
& 1.00\\\midrule
Dolly-M~\cite{bactrian,dolly}\newline Arabic
& \caseoriginal{1}
\casegloss{Which are programming languages? \ldots{} \textbf{snake}, Scala, rust, \ldots{}}
& \caseoriginal{2}
\casegloss{\textbf{Snake}, Scala, Java, \ldots{}}
& Both the question and the answer use the Arabic word for a snake in place of Python. The question also translates the programming language Rust as rust on metal.
& 1.67\\\midrule
MIDB~\cite{midb}\newline Chinese
& \caseoriginal{3}
\casegloss{Make a pun about bananas.}
& \caseoriginal{4}
\casegloss{\ldots{} Because it was chosen! (``Was chosen'' sounds like ``top'' in Chinese.) \ldots{}}
& The supposed pun fails in Mandarin. ``Was chosen'' (\emph{b\`ei xu\v{a}nzh\`ong}) and ``top'' (\emph{d\v{\i}ngb\`u}) sound different.
& 1.33\\\bottomrule
\end{tabular*}
\par\smallskip\begin{minipage}{\linewidth}\footnotesize Translations are italicized. Scores average content, language/translation, and localization (1--5 each, Section~\ref{sec:quality}).\end{minipage}
\end{table*}

\section{Introduction}\label{sec:intro}
Multilingual large language models (LLMs) must follow instructions in the language their users choose. During instruction tuning, the student LLM learns to generate an appropriate response to a request and any accompanying input~\cite{aya,coach}. A useful instruction must make sense in the target language, and its answer must respect local terminology and conventions. The dataset as a whole must also cover a range of tasks and domains.

Writing and reviewing instructions across languages requires considerable human effort. For the Aya dataset, human contributors spent eight months writing and revising instruction--response pairs~\cite{aya}. To reduce this manual effort, Alpaca prompts an LLM to generate English instructions and responses~\cite{alpaca}, and Alpaca-M extends these instructions to other languages through machine translation~\cite{bactrian}. However, we still face three challenges in synthesizing high-quality multilingual instruction data.

\textbf{First, synthesized instruction data can contain sample-level defects.} For example, the Alpaca-M instruction in Fig.~\ref{fig:motivation}(a) was translated from English into Chinese, but its spelling rule was never adapted. It asks for three words beginning with E and gives the choices as Chinese animal names. To apply the intended spelling rule, the student LLM must translate the names back into English. Even then, the supplied answer is wrong because it includes a word that translates to \emph{ant}, which begins with A. The spelling task has training value. Yet without a rule that works in Chinese, a student LLM that matches the supplied answer is rewarded for violating the instruction (see more quality issues in existing datasets in Table~\ref{tab:cases}). Such defects can therefore weaken a student LLM's ability to follow instructions across languages. Quantitatively, language experts gave Alpaca-M a mean content quality score 13.7\% lower than that of M-Claw (Table~\ref{tab:human-record}). Moreover, training the same 4B student LLM on Alpaca-M yielded only 62\% of the instruction-following score it achieved with our data (Fig.~\ref{fig:language}).

\textbf{Second, synthesized instruction data can have dataset-level gaps in task and domain coverage.} In Fig.~\ref{fig:motivation}(b), three instructions ask about an island in Spanish, a river in Tagalog and a forest in Chinese. Each question makes sense, yet all three teach the same skill, defining a word. Repetition leaves the student LLM with fewer opportunities to apply what it learns to unfamiliar tasks and settings. In our experiment, direct generation from seeds in nine languages achieved only 58.30\% domain comprehensiveness and produced no examples on cultural symbols, whose local meanings are important for understanding cultural practices across languages (Section~\ref{sec:quality}). As a result, the same student LLM scored 38.05\% on questions about cultural practices when trained on directly generated data, compared with 87.47\% when trained on our data under the same schedule (Table~\ref{tab:direct}).

\textbf{Third, both a single LLM and a fixed pipeline struggle to improve individual examples while filling gaps in the dataset.} In real-world data curation, language experts coordinate these responsibilities. They compare existing tasks to identify gaps in coverage and decide what to write next, and they iteratively review drafts with their colleagues, exchanging specific corrections until the examples are ready to accept~\cite{coach,msqe}. A single LLM given this entire workflow must track coverage across languages while designing a task and checking its own answer for correctness and local usage, so attending to one objective can distract it from another in the same context~\cite{made}. A fixed pipeline can divide the work by combining existing methods for cleaning and revision~\cite{alpacaclean,midb} with selection for diversity~\cite{car,mdaq}. However, for a fixed cleaning-then-revision pipeline, finding an error after revision does not send the draft back for another edit. In our experiment, 11.3\% of edited examples still failed inspection and needed further revision before acceptance (Section~\ref{sec:ablation}). For example, the Indonesian draft in Algorithm~\ref{alg:synthesis} was accepted on its third inspection. Likewise, selecting diverse tasks from an existing pool does not reveal which skills or domains remain scarce among the accepted examples in each language. Those gaps can therefore go unaddressed in later batches. The missing link is feedback between the stages, so that failed checks trigger further editing and inspection, and gaps in the growing dataset guide the next round of writing. In Section~\ref{sec:ablation}, the single LLM and the fixed pipeline score 4.76\% and 3.13\% below M-Claw, respectively, on the mean scores of data quality and domain comprehensiveness.

\begin{figure*}[t]\centering
\includegraphics[width=0.9\textwidth]{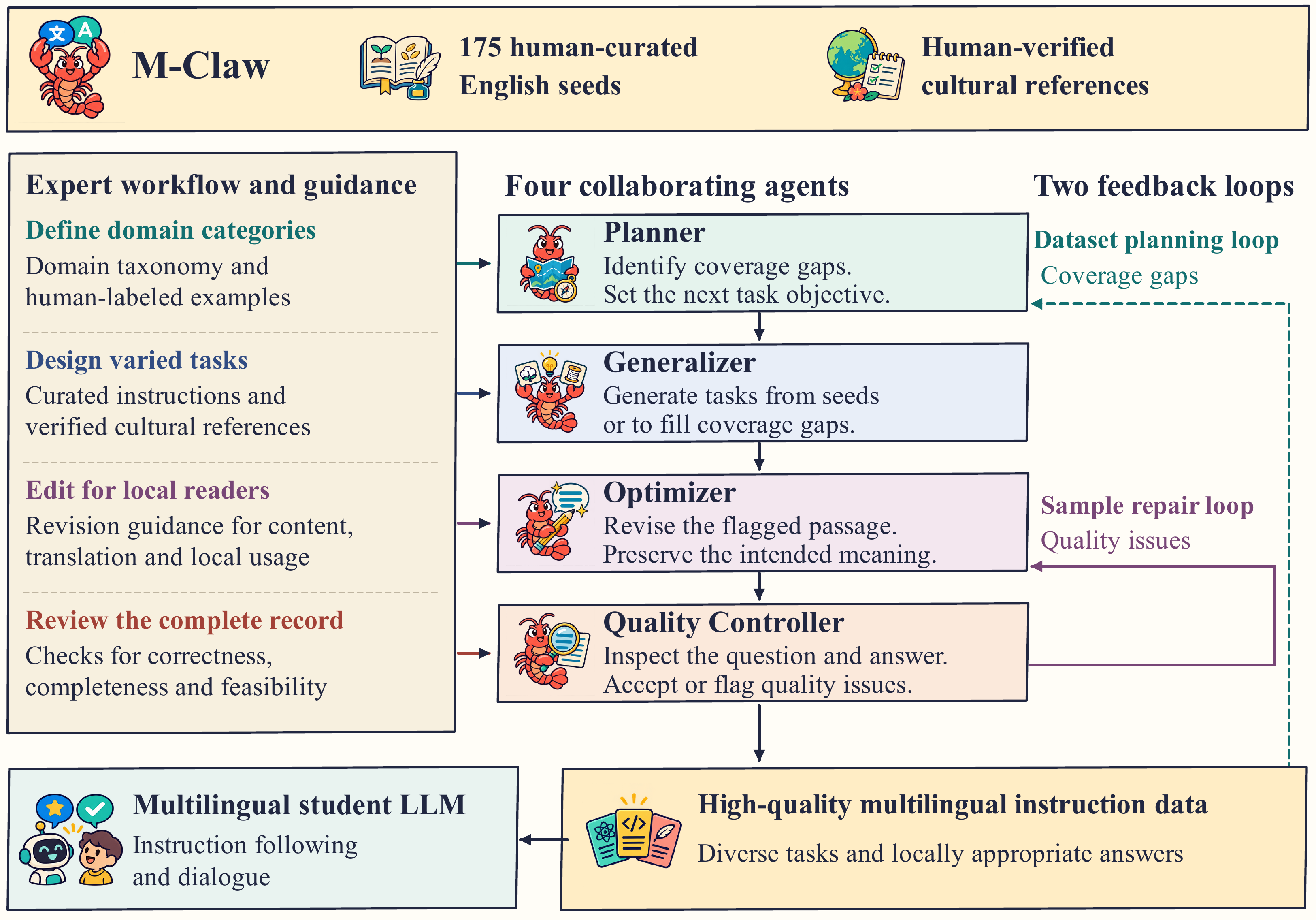}
\caption{M-Claw synthesizes a multilingual instruction dataset from human-curated seeds. Four agents plan and generate new tasks, then edit and review the resulting examples.}\label{fig:workflow}\end{figure*}

To address these challenges, we propose M-Claw, a four-agent framework for synthesizing multilingual instruction data (Fig.~\ref{fig:workflow}). \textbf{First,} to improve individual examples, the Quality Controller checks the instruction, input and answer together for errors in content, translation and local usage. The Optimizer revises the affected passages while preserving the skill the example is meant to teach. \textbf{Second,} to broaden coverage, the Planner examines which skills and domains the existing examples cover in each language, and the Generalizer uses a seed to write a new task for a gap the Planner identifies. \textbf{Third,} to coordinate these decisions, we follow the way language experts divide the work and review one another's contributions. We give each agent a separate context with the relevant expert knowledge, including a domain taxonomy for planning, task examples and cultural references for writing, and distinct criteria for editing and inspection (Table~\ref{tab:role}). Two feedback loops govern how the agents use one another's findings. In the \emph{sample repair loop}, a failed check sends the example back to the Optimizer, and the Quality Controller must inspect the revision before accepting it. In the \emph{dataset planning loop}, each accepted example updates the domain counts and tasks the Planner consults when deciding what the Generalizer should write next. With the same English seeds and agent backbone model, M-Claw produces higher-quality examples than direct generation and increases domain comprehensiveness from 58.30\% to 89.79\% (Section~\ref{sec:quality}).

We use M-Claw to synthesize 27,000 examples in nine languages. Both the automatic evaluator and language experts rate the quality of M-Claw data higher than that of Alpaca-M and the human-curated Aya dataset. M-Claw also achieves the highest domain comprehensiveness among the datasets compared in Fig.~\ref{fig:quality}. To test whether these improvements carry over to the student LLM, we fine-tune the same 4B model on each dataset and evaluate the resulting models across nine languages. Across four benchmarks spanning instruction following, dialogue and cultural understanding, the student LLM trained on M-Claw data achieves the highest average score among existing methods, surpassing the second-best by 85.4\%.

Our contributions are as follows.
\begin{itemize}
\item We identify sample-level defects and gaps in dataset-level coverage in multilingual instruction synthesis and propose four roles guided by expert knowledge to improve sample quality and domain comprehensiveness. Across the four automatic measures of data quality and domain comprehensiveness, M-Claw scores 11.1\% higher on average than direct generation (Section~\ref{sec:quality}).
\item We design a multi-agent framework for multilingual data synthesis with two feedback loops. One returns flawed examples for revision and reinspection. The other uses gaps in the accepted data to guide the next task. Training on the resulting data improves the mean score of the student LLM across four multilingual and cultural benchmarks by 85.4\% over the second-best method.
\item We release the nine-language dataset and synthesis code\footnote{\url{https://github.com/lunyiliu/M-Claw}}.
\end{itemize}

\section{Related Work}
\subsection{Multilingual Instruction Datasets}
One way to build a multilingual instruction dataset is to start with tasks in one language and carry them into others. Alpaca uses an LLM to expand a small set of English seed instructions~\cite{alpaca}. Bactrian-X~\cite{bactrian} translates English requests from Alpaca and Dolly~\cite{dolly} and generates responses in each target language to produce two multilingual subsets, which we denote as Alpaca-M and Dolly-M, respectively. Translating the same requests gives different languages comparable tasks. For an instruction that tests spelling or wordplay, however, the translation can change which answers satisfy the task, as Fig.~\ref{fig:motivation}(a) illustrates. Aya takes a different approach. Its contributors can write instructions in their own languages and choose examples that draw on local knowledge~\cite{aya}. This gives authors control over both the wording and the choice of task, but requires sustained human effort across languages.

Compared with existing methods, M-Claw gives its agents criteria developed by language experts to guide how they write and review examples. The resulting data score higher on quality than direct generation (Fig.~\ref{fig:quality}), while experts need not write each example themselves, reducing the cost.

\subsection{Expert-Guided Data Refinement}
Quality problems in an existing dataset can be addressed by selecting examples or revising them. CaR ranks examples using a model trained to reflect expert preferences and uses clustering to preserve variety during selection~\cite{car}. M-DaQ applies quality and semantic diversity criteria to multilingual example retrieval~\cite{mdaq}. Selection can preserve a rare skill when the pool contains an example of it. However, a skill absent from the pool still requires generalizing to a new instruction. Revision can recover the value of an example that selection would discard. CoachLM learns how to revise instruction data from expert edits~\cite{coach}. MIDB brings multilingual criteria into revision, including translation quality and fit to local conventions~\cite{midb}.

Compared with existing methods, M-Claw can both inspect individual examples and improve their quality. Although a fixed pipeline can combine inspection and revision, M-Claw goes further by enabling the Quality Controller and the Optimizer to collaborate through feedback on each revision.

\subsection{Multi-Agent Systems}
LLM-based multi-agent systems divide a task among agents that exchange intermediate results. In multilingual evaluation, MADE combines the analysis of benchmark scores with the inspection of individual responses to diagnose language-specific errors~\cite{made}.

Compared with existing methods, M-Claw specializes the multi-agent pipeline for multilingual instruction data synthesis by introducing two feedback loops. In the \emph{sample repair loop}, the Quality Controller identifies errors in meaning or local usage, the Optimizer revises the affected passage, and the Quality Controller checks the revision. In the \emph{dataset planning loop}, each accepted example updates the tasks and domains covered in its language. The Planner uses this feedback to identify a gap, and the Generalizer writes a new instruction to fill it.

\section{Methodology}

Fig.~\ref{fig:workflow} shows how M-Claw synthesizes a training dataset from seed instructions. Its four roles follow the work of language experts, who select domains, design tasks, edit drafts for local readers and review complete examples. For each new example, the Planner selects a learning objective and a target language. The Generalizer uses a seed to write an instruction, any input it requires and a target answer. The Optimizer edits this draft, and the Quality Controller inspects it against expert criteria. Accepted examples enter the training dataset and inform the next planning decision.

\begin{table*}[!t]\centering\footnotesize
\caption{Expert knowledge, its sources, and its application in each role.}\label{tab:role}
\setlength{\tabcolsep}{0pt}\renewcommand{\arraystretch}{1.0}
\begin{tabular}{@{}>{\raggedright\arraybackslash}p{.389\linewidth}@{\hspace{.018\linewidth}}>{\raggedright\arraybackslash}p{.251\linewidth}@{\hspace{.018\linewidth}}>{\raggedright\arraybackslash}p{.116\linewidth}@{\hspace{.018\linewidth}}>{\raggedright\arraybackslash}p{.190\linewidth}@{}}
\toprule
\textbf{Role and expert knowledge} & \textbf{Example application} & \textbf{Source} & \textbf{Expert contribution}\\
\midrule
\textbf{Planner.} Domain hierarchy with labeled examples defining each category.
& Inspect textile tasks, then search for a task on mine-slope stability.
& Liu et al.~\cite{anchor} & 2,728 in-domain human annotations\\
\addlinespace[3pt]
\textbf{Generalizer.} 175 tasks written by the Self-Instruct team, guidance on register and usage, and references on local practices.
& Adapt a childhood-habits seed into a Spanish task about greetings and table manners.
& \cite{selfinstruct,midb,cmining,msqe} & Native-level language proficiency, mean experience of 5 years, 6 cultures\\
\midrule
\textbf{Optimizer.} \emph{Content (10).} Context, feasibility, naturalness of the request, richness, readability, relevance, timeliness, completeness, correctness and safety.
& Include the passage that the instruction asks the student LLM to summarize.
& MIDB~\cite{midb},\newline M-DaQ~\cite{mdaq} & 23 translation and localization specialists, mean experience of 8.4 years\\
\addlinespace[2pt]
\emph{Translation (6).} Fluency, style, spelling, grammar, omissions and mistranslations.
& Restore a missing \emph{not} in a translated safety instruction.
& & 16 languages, over 485 person-days\\
\addlinespace[2pt]
\emph{Localization (4).} Cultural practices, regional terminology, historical or religious perspectives, and local expressions.
& Ask which Chinese animal names begin with \emph{e} when written in pinyin.
& & \\
\midrule
\textbf{Quality Controller.} General checks: correctness, feasibility, completeness and readability. Multilingual checks: translation artifacts, locale fit and English-centric assumptions.
& Flag an unsupported claim about Western names in a task on Indonesian honorifics.
& CoachLM~\cite{coach}, MIDB~\cite{midb} & 17 language editors, mean experience of 11.3 years\\
\bottomrule
\end{tabular}\end{table*}

\subsection{Expert Guidance}

\subsubsection{Learning from Language Experts}

Language experts preparing instruction data consider what a student can already learn from the examples in each language. If many questions teach word definitions, a writer can select a different skill and compose a question and answer that demonstrate it. A colleague then reviews the pair, checking whether a local reader could follow the instruction and learn that skill from the answer. For example, in MIDB, specialists in translation, localization and editing used multiple rounds of review to refine multilingual training pairs~\cite{midb}.

\textbf{A training-data example.} Consider how language experts would curate the Chinese animal data piece in Fig.~\ref{fig:motivation}(a). If the dataset already covers word meanings, the expert planning the next task can use the same vocabulary to teach spelling in pinyin, the romanization of Chinese. A writer drafts a question asking which three animal names begin with \emph{e} and supplies a list of choices and an answer. An editor notices that only one of the original choices, emu, meets the intended spelling rule. The editor specifies pinyin in the question and adds goose and crocodile so that three choices qualify. A reviewer then checks each choice against the rule. Goose (\emph{\'e}) belongs in the answer, whereas eagle (\emph{y\=ing}) begins with \emph{y}. If the answer still includes eagle, the reviewer can return that choice to the editor for correction.

Choosing spelling as the next objective depends on what the dataset already teaches. Checking the answer depends on the spelling of each name in this particular question. These two perspectives on quality and coverage (Fig.~\ref{fig:motivation}) inspire the four roles in M-Claw. The Planner identifies a gap and the Generalizer writes a new task to fill it. The Optimizer edits the draft and the Quality Controller (QC) reviews the complete example.

\subsubsection{From Language-Expert Criteria to Agent Decisions}

We draw on taxonomies, task examples, and quality criteria that instruction-tuning researchers and professional language specialists developed or validated in prior studies (Table~\ref{tab:role}). Each role receives this guidance in its context. The Planner receives the expert-defined domain taxonomy in~\cite{anchor}. Its 235 fine-grained labels identify subject domains within 38 broader domains. The Planner can thus compare civil and criminal law within the legal domain, or mining and textiles within industry.

For the Generalizer, Self-Instruct seeds illustrate how to frame a task and answer it~\cite{selfinstruct}. To ground a new task in a local practice, it draws on existing pools of human-verified cultural sources~\cite{cmining,msqe}. A passage on Spanish naming customs, for instance, supplies the surname order needed to answer a question.

For the Optimizer, we adopt the criteria MIDB specialists used to edit multilingual instructions and answers~\cite{midb}. Ten content, six translation, and four localization criteria guide edits such as supplying missing input, restoring a negation, or choosing a locally familiar term.

QC checks the edited pair for correctness, feasibility, completeness, and readability following the checklist proposed in CoachLM~\cite{coach}, plus the multilingual checklists for translation artifacts, locale fit, and English-centric assumptions~\cite{midb}. It flags the passage requiring revision, e.g., a familiar English loanword may not fit a Tagalog answer, or a literal translation that changes the meaning warrants revision.

\subsection{Agent Roles}

Using the expert knowledge in Table~\ref{tab:role}, we specify each role's goal, inputs, requirements, and expected output in its prompt, as summarized below.

\subsubsection{Planner}

The Planner queries domain counts and retrieves related examples to inspect their instructions, inputs and answers. It then specifies the seed, language and learning objective for the Generalizer. It may also retain suitable examples or request revision. These decisions require reading the tasks behind the counts. For example, the Planner found that existing Tagalog tasks already covered textile production planning, including how to schedule work at a weaving cooperative. It therefore kept those tasks and searched for material in two underrepresented domains, mining and electronics manufacturing.

\subsubsection{Generalizer}

The Generalizer writes a new instruction, any supporting input and a target answer for the objective selected by the Planner. It can add a reasoning step or develop a new question on another subject while preserving the assigned skill. For example, the Generalizer used a seed about childhood habits to write a Spanish-language instruction asking how people in Spain greet one another, behave at the table, and show respect to elders.

A change of setting can also change the correct answer. For a cultural task, the objective specifies both the community being discussed and the language of the reply. A Spanish explanation of a practice in another country, for example, must preserve the people, location and conditions in the reference.

\begin{algorithm*}[!t]
\small
\caption{One synthesis decision in M-Claw}\label{alg:synthesis}
\begin{minipage}[t]{.48\textwidth}\vspace{0pt}\raggedright
\textbf{Input:} Dataset $D$, seeds, cultural references, target counts by language and local revision limit $r$.\par
\begin{list}{\arabic{algstep}.}{\usecounter{algstep}\setlength{\leftmargin}{1.7em}\setlength{\labelwidth}{1.3em}\setlength{\labelsep}{.4em}\setlength{\itemsep}{1pt}\setlength{\topsep}{3pt}\setlength{\parsep}{0pt}}
\item\label{step:plan} \textsc{Planner}: inspect domain counts and related tasks in $D$. Select a language, objective, seed and any supporting reference.
\item\label{step:generate} \textsc{Generalizer}: draft an instruction, any required input and an answer for the objective.
\item\label{step:edit} \textsc{Optimizer}: edit the draft using Table~\ref{tab:role}.
\item\label{step:inspect} \textsc{Quality Controller}: inspect the complete example. Return acceptance or the failed checks and passages.
\item \textbf{while} local issues remain and $r>0$ \textbf{do}
\item \hspace*{.8em}\textsc{Optimizer}: revise the flagged passages.
\item\label{step:recheck} \hspace*{.8em}\textsc{Quality Controller}: reinspect the example. $r\gets r-1$.
\item\label{step:store} \textbf{if} accepted, add or replace the example in $D$ and update its domain count.
\item\label{step:next} Return $D$ and the review outcome to the \textsc{Planner}.
\end{list}
\end{minipage}\hfill
\begin{minipage}[t]{.48\textwidth}\vspace{0pt}
\textbf{Walkthrough of an Indonesian training example.}
The Planner selected a programming task and asked for clearer explanations of two forms of address (line~\ref{step:plan}). The Generalizer wrote a task asking the student LLM to complete a Python function for diplomatic correspondence (line~\ref{step:generate}). Its answer used \emph{Yang Mulia} (Your Excellency) for a diplomatic title and \emph{Bapak} or \emph{Ibu} for ordinary respectful address.\par\smallskip\noindent
After the Optimizer's first edit, QC flagged the claim that Westerners prefer first names. The Optimizer removed the generalization and explained the distinction in terms of the recipient's title. On reinspection, QC found that the example calls still used names from other locales. The Optimizer changed \emph{Duta Besar John Doe} to \emph{Duta Besar Budi Santoso} while preserving the function's logic. QC accepted the example on its third inspection (lines~\ref{step:inspect}--\ref{step:recheck}). \par\smallskip\noindent
The Planner then received the accepted example and the updated domain counts (lines~\ref{step:store}--\ref{step:next}).

\end{minipage}
\end{algorithm*}

\subsubsection{Quality Controller}

QC reads the instruction, input and answer together, marking each check as pass or fail. It checks whether the student has enough information to complete the task, whether the answer meets its constraints and whether the wording fits the intended audience. A fluent summary, for example, still makes a poor training pair if the passage to be summarized is missing.

It accepts an example that meets the quality checklists or reports the affected passage and the criterion it fails. Locating the defect allows the Optimizer to revise that passage while retaining useful parts of the example. In the Indonesian programming example in Algorithm~\ref{alg:synthesis}, QC locates an unsupported claim about Western naming practices in an otherwise useful explanation.

\subsubsection{Optimizer}

The Optimizer edits the instruction, input or answer while preserving the task's purpose. When QC flags a problem, the Optimizer uses the relevant editing criterion in Table~\ref{tab:role} to decide whether to revise the affected passage or restructure the instruction and answer together. In Fig.~\ref{fig:motivation}(a), fluent Chinese wording leaves an English spelling test unusable. Changing the alphabetic criterion to pinyin keeps the learning objective and makes the answer verifiable in Chinese. The Optimizer must then apply that rule to the answer choices and return the complete pair for review, keeping its edit notes separate.

\subsection{Feedback Loops}

M-Claw coordinates its four roles through two feedback loops. The sample repair loop guides revisions to individual examples, while the dataset planning loop guides the choice of new tasks to fill gaps in coverage. To show how the four agents collaborate through these two loops, we trace one example from planning to the next dataset update in Algorithm~\ref{alg:synthesis}. The Indonesian training example alongside the algorithm shows what each loop carries forward. The Optimizer receives the particular passage that needs revision. The next Planner decision receives the reviewed example and its place in the dataset. Specifically:

\subsubsection{Sample Repair Loop}

QC flags the passage in the instruction, input or answer that contains a quality issue. The Optimizer revises the example against the expert editing guidelines, and QC inspects the revision (lines~\ref{step:inspect}--\ref{step:recheck}). In the walkthrough, a second inspection finds unsuitable names that remain in the code examples. The loop ends at acceptance or the local revision limit.

\subsubsection{Dataset Planning Loop}

The Planner reads domain counts and neighboring tasks to identify missing or repeated skills (line~\ref{step:plan}). Once an example is accepted, its domain and content become available to the next planning decision (lines~\ref{step:store}--\ref{step:next}). Counts reveal scarce subjects, while reading the examples reveals skills that recur across subjects.

\subsection{Synthesis of Multilingual Instruction Data}

\subsubsection{Seeds and Task Definitions}

We start with 175 human-written English seed instructions from Self-Instruct~\cite{selfinstruct}. They illustrate what distinguishes one task from another. Extraction asks a student to identify information in a supplied input, for example, while summarization asks it to express that information more concisely. Either skill can be practiced on a new subject in another language.

Cultural references serve a different purpose. For example, a task about forms of address needs evidence about the relationship between speaker and listener, since that relationship can change the appropriate answer. Cultural topic lists~\cite{cmining} help locate relevant passages for the Generalizer. The Generalizer can use a human-verified reference to ground the answer in that setting.

Given the selected seeds and any supporting passages, M-Claw produces training examples with three fields. The \emph{instruction} states the task, the optional \emph{input} supplies the text or data the task refers to, and the \emph{answer} gives the target response in the requested language.

\subsubsection{Dataset Distribution}

\begin{figure}[t]\centering
\includegraphics[width=\columnwidth]{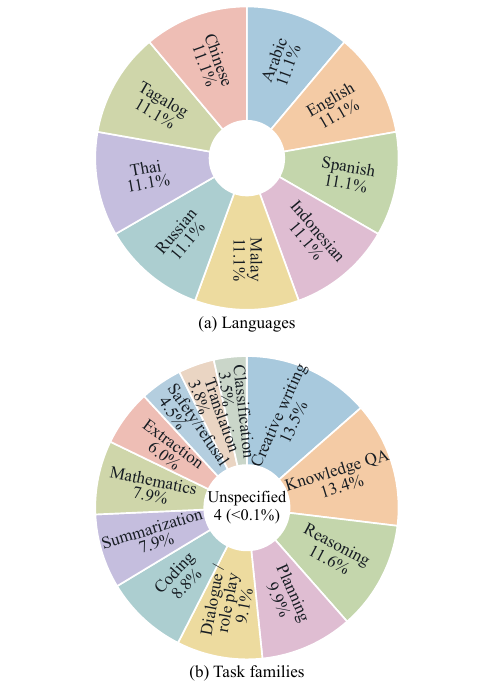}
\caption{Language and task distributions in the M-Claw training dataset.}\label{fig:dist}
\end{figure}

Fig.~\ref{fig:dist}(a) shows that the dataset contains 3,000 examples each in Arabic, Chinese, English, Indonesian, Malay, Russian, Spanish, Tagalog and Thai. These languages are spoken across regions ranging from East and Southeast Asia to the Middle East, Europe and the Americas. Fig.~\ref{fig:dist}(b) shows the range of tasks in the dataset, including diverse capabilities such as creative writing, mathematical reasoning, coding and information extraction.

\subsection{Training a Multilingual Model}

We fine-tune a multilingual base model on the resulting dataset. Given instruction $i$, optional input $x$ and target response $y$, the model maximizes $\sum_t\log p_\theta(y_t\mid i,x,y_{<t})$. Across the training dataset $D$, this gives the loss
\begin{equation}
\mathcal{L}(\theta)=-\sum_{(i,x,y)\in D}\sum_{t=1}^{|y|}\log p_\theta(y_t\mid i,x,y_{<t}).
\end{equation}
Only response tokens contribute to the loss. At inference time the student receives new requests in different languages and generates its own answer. 
\section{Experiments}\label{sec:exp}
\subsection{Implementation Details}
Following prior multilingual studies~\cite{msqe,made}, we use Qwen3.7-Plus~\cite{qwen37plus} as the main agent backbone model and GLM-5.1~\cite{glm51} as a judge LLM. Since each role has its own context, we determine its temperature according to how much freedom its decisions require and its output limit according to what it must produce. Because planning and generation require the most freedom to explore alternatives, the Planner uses a temperature of 0.7 and up to 8,192 tokens to plan a batch of tasks across domains, while the Generalizer uses 0.8 and up to 4,096 tokens to develop a seed into a complete example in a new setting. When revising a draft, the Optimizer needs enough latitude to rewrite a passage while keeping the edit focused on the defect QC identified, so we lower its temperature to 0.3 but retain the 4,096-token limit for a complete revision. QC needs the least freedom because it must apply the same criteria consistently across drafts, so we set its temperature to 0.0 and allow 2,048 tokens for its verdict and a brief explanation of any defects. Our comparison includes a direct data distillation baseline (Direct). For each language, Direct cycles through the same English seed instructions and cultural sources as M-Claw. Given a seed, the same backbone model directly produces a new instruction, optional input and response in one call.

We fine-tune Qwen3-4B-Base separately on each training dataset using full-parameter training in bfloat16, batch size 64, a 4,096-token sequence limit and a learning rate of $10^{-5}$ with 3\% warmup and cosine decay. We evaluate the final checkpoint after six epochs. Section~\ref{sec:direct} also compares student LLMs trained with matched numbers of supervised response tokens.
\subsection{Research Questions}
We study the following research questions (RQs). \textbf{RQ1.} How good are the training examples, and how do the datasets compare in domain comprehensiveness? \textbf{RQ2.} How closely do automatic quality ratings agree with human language experts? \textbf{RQ3.} How well do student LLMs trained on these data perform on downstream tasks in multilingual settings? \textbf{RQ4.} How does M-Claw compare with direct data distillation from the same agent backbone model? \textbf{RQ5.} How do the individual agent roles and their feedback loops contribute to M-Claw? \textbf{RQ6.} How does the choice of agent backbone model affect data quality? \textbf{RQ7.} How does the benefit of M-Claw training data vary with the size of the student LLM?

\subsection{RQ1: Data Quality and Domain Comprehensiveness}\label{sec:quality}
\textbf{Evaluation setup.} To examine the two challenges identified in Section~\ref{sec:intro}, we compare M-Claw with human-curated Aya~\cite{aya}, machine-translated Alpaca-M~\cite{bactrian}, and the direct distillation baseline (Direct). All four datasets cover the same nine languages and are comparable in size. Following prior work~\cite{midb,mdaq}, we estimate mean quality from 500 randomly sampled examples per dataset to balance between errors and resource limitations. In contrast, domain comprehensiveness depends on which domains the dataset as a whole represents. Therefore, we label every example with a lightweight domain tagging model provided by Liu et al.~\cite{anchor}.

\textbf{Example quality.} Following the multilingual quality criteria of MIDB~\cite{midb}, we ask the judge LLM to read each sampled instruction, optional input and answer together, with the dataset name hidden. It rates \emph{content} for the information needed to complete the task and the correctness of the answer, \emph{language and translation} for fluency and preservation of meaning, and \emph{localization} for the fit of wording, references and conventions to the setting. On each five-point scale, one indicates an unusable example, three a need for substantive improvement, and five that the criterion is fully met.

\begin{figure}[t]\centering
\includegraphics[width=\linewidth]{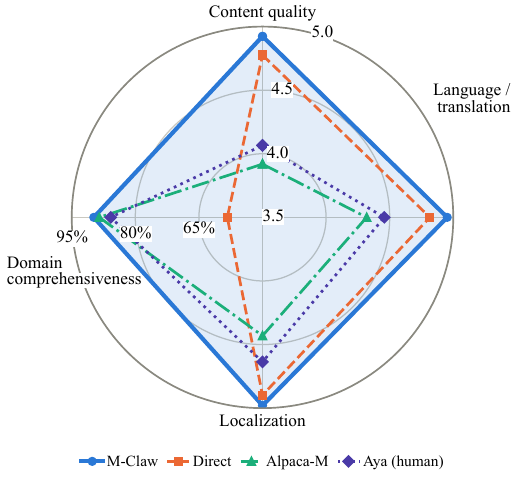}
\caption{Automatic ratings of data quality (five-point scales) and domain comprehensiveness (\%) on representatitive multilingual datasets.}\label{fig:quality}
\end{figure}

\begin{figure}[t]\centering
\includegraphics[width=0.9\columnwidth]{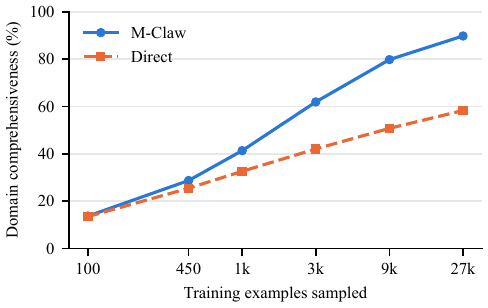}
\caption{Domain comprehensiveness by number of examples sampled.}\label{fig:coverage-budget}
\end{figure}

\textbf{Domain comprehensiveness.} Let $N$ denote the total number of examples in the dataset, $M$ the number of domains in the taxonomy, and $n_j$ the number of examples in domain $j$. Domain coverage is the expected fraction of domains represented in a random draw of $k$ examples without replacement,
\[
C_k=\frac{1}{M}\sum_{j=1}^{M}\left(1-\frac{\binom{N-n_j}{k}}{\binom{N}{k}}\right).
\]
In Fig.~\ref{fig:quality}, we report $C_k$ at $k=N$ and vary $k$ to study smaller samples in Fig.~\ref{fig:coverage-budget}.

\textbf{Results and analysis.} M-Claw leads on all three measures of example quality, with its largest gain over the second-best method in content (Fig.~\ref{fig:quality}). When QC finds that an answer is incomplete or no longer satisfies the instruction in the target language, the Optimizer revises it and QC checks it again. Such a correction can change what an otherwise fluent example teaches, as when adapting a spelling rule to pinyin changes which answers qualify (Fig.~\ref{fig:motivation}(a)). Consistent with this explanation, content shows the largest drop of the three quality ratings when feedback is removed (Table~\ref{tab:ab}).

M-Claw also ranks first in domain comprehensiveness, representing 89.79\% of the domains (Fig.~\ref{fig:quality}). The Planner tracks which domains earlier batches have missed, so the Generalizer can use a familiar seed to develop a task on a subject the dataset still lacks. For example, M-Claw includes tasks on constitutional law, cultural symbols, and textiles, all absent from Direct. In Fig.~\ref{fig:coverage-budget}, M-Claw's lead over Direct in domain comprehensiveness grows with sample size and reaches 31.5 percentage points at full dataset scale, indicating that M-Claw exposes the student LLM to knowledge from a wider range of domains at every sample size tested.

\subsection{RQ2: Agreement Between Human and Automatic Quality Ratings}
\textbf{Evaluation setup.} Language experts can assess the quality of multilingual instruction data, but the cost of expert review makes it difficult to evaluate entire datasets this way. We therefore conduct a small-scale human evaluation to determine how closely the automatic data-quality ratings in RQ1 agree with expert judgment. Note that assessing domain comprehensiveness by hand would require a much larger sample: Fig.~\ref{fig:coverage-budget} shows that differences between datasets grow as rarer domains appear. For this dataset-level measure, we therefore draw on the validation of the automatic domain tagging model by Liu et al.~\cite{anchor}, who report agreement with human annotators of 79.4\% on tagged domain labels.

We recruited ten language experts from a multinational company's language service center, with an average of 5.22 years of experience in translation, localization, and editing, to assess M-Claw, human-authored Aya and Alpaca-M across nine languages. For expert review, we selected a random sample of 20 automatically scored examples from each dataset in each language. Experts read the instruction, optional input and answer together and used the same rubric as the judge LLM to score \emph{content}, \emph{language and translation}, and \emph{localization} from one to five, with dataset identities and automatic ratings hidden. None of the authors served as an expert reviewer.

\begin{table}[t]\centering\footnotesize
\caption{Expert ratings of multilingual training data.}\label{tab:human-record}
\begin{tabular}{lrrr}\toprule Training dataset & Content & Language & Localization\\\midrule
Aya (human) & 3.650 & 4.296 & 4.668\\
Alpaca-M & 3.689 & 4.306 & 4.667\\
M-Claw & \textbf{4.272} & \textbf{4.644} & \textbf{4.711}\\
\bottomrule\end{tabular}
\par\smallskip\begin{minipage}{\linewidth}\footnotesize Scores are means on a five-point scale, with the same data-quality criteria.\end{minipage}
\end{table}
\begin{figure*}[t]\centering
\includegraphics[width=\linewidth]{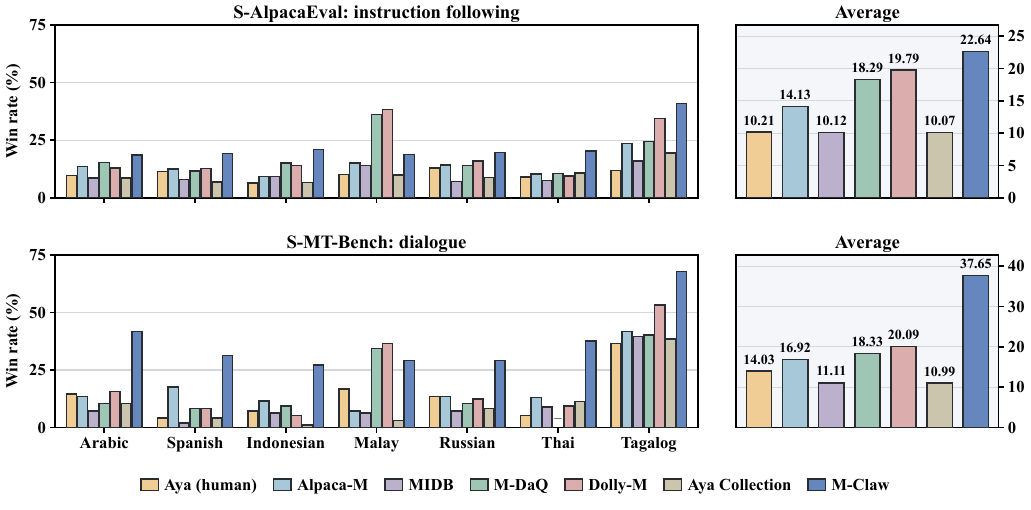}
\caption{Downstream tasks comparison on instruction following and dialogue by language (\%).}\label{fig:language}
\end{figure*}
\begin{table*}[t]\centering\small
\caption{Downstream tasks of cultural understanding on SAGE and NormAD (\%).}\label{tab:downstream}
\resizebox{0.9\linewidth}{!}{\begin{tabular*}{.98\linewidth}{@{\extracolsep{\fill}}lrrrrrrrrr@{}}\toprule
& \multicolumn{3}{c}{SAGE} & \multicolumn{6}{c}{NormAD}\\\cmidrule(lr){2-4}\cmidrule(l){5-10}
Training dataset & Chinese & Spanish & Overall & Asia-Pacific & Europe & Middle East & Africa & Americas & Overall\\\midrule
\multicolumn{10}{@{}l}{\textit{Human-curated}}\\
\midrule
\hspace{0.65em}Aya (human)~\cite{aya} & 67.06 & 48.11 & 57.91 & 0.00 & 0.00 & 0.00 & 0.00 & 0.00 & 0.00\\
\midrule
\multicolumn{10}{@{}l}{\textit{Synthesized}}\\
\midrule
\hspace{0.65em}Aya Collection~\cite{aya} & 63.76 & 42.68 & 53.59 & 0.11 & 0.23 & 0.00 & 0.35 & 0.00 & 0.15\\
\hspace{0.65em}Alpaca-M~\cite{bactrian} & 59.29 & 63.73 & 61.44 & 6.67 & 5.32 & 10.96 & 7.96 & 3.80 & 6.39\\
\hspace{0.65em}Dolly-M~\cite{bactrian} & 51.53 & 59.95 & 55.60 & 3.78 & 1.70 & 2.63 & 4.50 & 4.11 & 3.10\\
\midrule
\multicolumn{10}{@{}l}{\textit{Quality-enhanced}}\\
\midrule
\hspace{0.65em}MIDB~\cite{midb} & 27.53 & 16.67 & 22.29 & 0.00 & 0.00 & 0.00 & 0.00 & 0.00 & 0.00\\
\hspace{0.65em}M-DaQ~\cite{mdaq} & 47.76 & 41.56 & 44.77 & 0.00 & 0.00 & 0.00 & 0.00 & 0.00 & 0.00\\
\midrule
\textbf{M-Claw (ours)} & \textbf{91.76} & \textbf{82.87} & \textbf{87.47} & \textbf{36.93} & \textbf{31.48} & \textbf{41.67} & \textbf{39.45} & \textbf{34.81} & \textbf{35.53}\\
\bottomrule\end{tabular*}}
\par\smallskip\begin{minipage}{0.9\linewidth}\footnotesize Asia-Pacific includes East, Southeast and South Asia and Oceania.\end{minipage}
\end{table*}
\textbf{Results and analysis.} The experts gave M-Claw the highest mean rating on all three dimensions (Table~\ref{tab:human-record}). According to these ratings, M-Claw combines more accurate and complete answers with more natural wording and better use of local conventions.

We assess agreements between automatic judges and human ratings at two levels: sample-level and dataset-level preferences. We infer expert and judge preferences from the mean of the three quality scores when comparing two examples from different datasets, and from the mean across examples when comparing two datasets. Among pairs for which both the experts and the judge expressed a preference, sample-level agreement averaged 79.9\% across languages and dataset-level agreement reached 88.5\%. For comparison, human expert agreed on 74.0\% of pairwise dataset rankings with each other (inter-annotator agreement, IAA). The high agreement at both levels, exceeding this IAA reference, suggests that automatic ratings can be considered as a reliable proxy for comparing the quality of training datasets at scale.

\subsection{RQ3: Downstream Capabilities in Multilingual Settings}
Prior work~\cite{gaoyao} found that multilingual LLMs still differed substantially in their ability to follow flexible user instructions, carry context across dialogue turns, and apply cultural knowledge to a local situation. We therefore select instruction following, dialogue and cross-cultural reasoning as the three key capabilities for our downstream evaluation.
\subsubsection{Baselines}
We compare M-Claw with strong external multilingual baselines that fall into three groups. The \emph{human-curated} baseline is Aya, whose contributors wrote instructions and answers in their own languages~\cite{aya}. The \emph{synthesized} baselines include the Aya Collection, which expands the Aya project's human-authored data with automatically templated and translated examples~\cite{aya}, and Alpaca-M and Dolly-M, which pair translated instructions with generated answers~\cite{bactrian}. The \emph{quality-enhanced} baselines are MIDB, which revises multilingual examples, and M-DaQ, which selects examples using quality and diversity criteria~\cite{midb,mdaq}.
\subsubsection{Evaluation tasks}
\textbf{Instruction following and dialogue.} AlpacaEval~\cite{alpacaeval} measures how well a model follows an instruction in a single turn, while MT-Bench~\cite{mtbench} tests whether it can use context from the first dialogue turn to answer a follow-up in the second. The prompts include tasks such as drafting emails and explaining concepts, and cover topics such as travel, technology, and science. GaoYao~\cite{gaoyao} expanded the language coverage of these benchmarks to create S-AlpacaEval and S-MT-Bench, respectively. We evaluate the student LLM in each language using the 241 prompts from S-AlpacaEval and 24 two-turn conversations from S-MT-Bench. As in MIDB~\cite{midb}, we use Qwen3-4B-Instruct-2507~\cite{qwen4binstruct} as a common answer reference due to its strong multilingual abilities from extensive training and distillation pipelines. Following the judging criteria of MIDB~\cite{midb} and GaoYao~\cite{gaoyao}, the judge LLM compares the student and reference answers on helpfulness, relevance, accuracy, depth, creativity, and level of detail, evaluating each pair in both orders to reduce position bias. We combine the two judgments into one outcome (a win in one order and a loss in the other count as a tie) and award the student 1 point for a win, 0.5 for a tie and 0 for a loss. We report the mean as a percentage, pooling both turns for dialogue.

\textbf{Cultural understanding.} We use SAGE, whose cultural experts developed and verified the reference answers~\cite{sage}, to assess cultural understanding in Chinese and Spanish and NormAD~\cite{normad} to test whether a student can choose an appropriate action in a given cultural setting. SAGE contains 425 Chinese and 397 Spanish questions~\cite{sage,gaoyao}. For multiple-choice and judgment questions we compare the answer with the reference. Following GaoYao~\cite{gaoyao}, we judge open-ended answers against reference points. Our judge LLM scores each reference point as covered (1), partly covered (0.5) or missing (0), and the answer earns credit if its mean is at least 0.5. We report the percentage earning credit across all three question types. NormAD presents scenarios about social practices in 75 countries. Its authors validated the reference labels on a human-annotated subset~\cite{normad}. We report exact-match accuracy, which therefore captures both the appropriateness of the decision and adherence to the requested answer format.

\subsubsection{Downstream results}

M-Claw leads on both instruction following and dialogue averagely across the evaluated languages (Fig.~\ref{fig:language}). The largest gain is in dialogue, where M-Claw leads the second-best method by 17.56 percentage points. When users refine a request, the student must adapt its answer while retaining the constraints from the preceding turn. The gain on this more demanding task shows the training value of high-quality instruction data for realistic conversations.

The M-Claw student leads on SAGE in both Chinese and Spanish (Table~\ref{tab:downstream}). On NormAD, the same student leads in all five regions, with an overall margin of 29.14 percentage points over the second-best method. This consistency across regions suggests that M-Claw data help the student apply cultural knowledge to everyday social situations across societies.

\subsection{RQ4: Comparison with Direct Data Distillation}\label{sec:direct}
\textbf{Evaluation setup.} A strong multilingual agent backbone may already produce useful training examples when prompted directly. To isolate the contribution of M-Claw's synthesis workflow, we therefore compare it with a direct distillation baseline (Direct), holding the agent backbone and seed instructions fixed. Given a seed instruction and a target language, Direct asks Qwen3.7-Plus to generate a new instruction, any required input, and an answer in one call. M-Claw uses the same model to plan and generate tasks, then inspect and revise the resulting examples through feedback.

We use two training setups to compare M-Claw and Direct. The first trains the student for the same number of epochs on each dataset. The second matches the total number of supervised response tokens by training longer on Direct, since M-Claw averages 663 such tokens per example and Direct averages 390. We use this comparison to rule out the possibility that M-Claw's gains arise solely from training the student on more response tokens.

\begin{table}[t]\centering\footnotesize
\caption{M-Claw and direct data distillation under matched training budgets (\%).}\label{tab:direct}
\begin{tabular}{lrrrr}\toprule Training dataset & SA & MT & SAGE & NormAD\\\midrule
Direct (matched epochs) & 21.60 & 27.81 & 38.05 & 0.00\\
Direct (matched tokens) & 18.49 & 22.64 & 34.55 & 0.00\\
M-Claw & \textbf{22.64} & \textbf{37.65} & \textbf{87.47} & \textbf{35.53}\\\bottomrule
\end{tabular}
\par\smallskip\begin{minipage}{\linewidth}\footnotesize SA denotes S-AlpacaEval and MT denotes S-MT-Bench. Scores are percentages. Matched tokens gives Direct the same cumulative budget of supervised response tokens as M-Claw.\end{minipage}
\end{table}
\textbf{Results and analysis.} M-Claw leads Direct on all four benchmarks under both matched epochs and matched tokens (Table~\ref{tab:direct}). With the supervised token budget matched, M-Claw still leads significantly. Additional passes over Direct give the student more exposure to the same answers and tasks, but do not close the gap. The advantage therefore persists when the amount of response text entering the training loss is held constant.

\subsection{RQ5: Contributions of Agent Roles and Feedback Loops}\label{sec:ablation}
\textbf{Evaluation setup.} To distinguish the contribution of each role from that of collaboration, we remove one role at a time and then vary how the roles work together. To balance the effectiveness and cost, in this ablation study, we synthesize a subset of 450 examples (50 per language) for each variant, including the full M-Claw framework. All variants use the same fixed seeds and the same experimental settings, with the ablated modules as the only difference.

\textbf{Agent roles.} On the dataset side, removing the Planner disables adaptive task selection, while removing the Generalizer disables the generalization of new instructions. On the sample side, removing QC skips inspection, while removing the Optimizer skips revision of the draft.

\textbf{Architecture.} To test whether one call can handle all four roles, a single prompt combines their objectives, editing guidelines and inspection checks and asks the model to revise internally before answering. To test feedback, a fixed pipeline runs all four roles once in sequence, disabling the sample repair and dataset planning loops.

\begin{table}[t]\centering\footnotesize
\caption{Ablation of agent roles and feedback on training data quality and comprehensiveness.}\label{tab:ab}
\begin{tabular*}{\linewidth}{@{}l@{\extracolsep{\fill}}rrrr@{}}\toprule Synthesis method & Content & Lang. & Localiz. & DC (\%)\\\midrule
\textbf{M-Claw (full)} &\textbf{4.970}&\textbf{4.961}&\textbf{4.984}&27.66\\\midrule
\multicolumn{5}{l}{\textit{Agent role ablation}}\\
\quad w/o Planner &4.703&4.954&4.789&25.53\\
\quad w/o Generalizer &4.667&4.919&4.847&24.26\\
\quad w/o Optimizer &4.913&4.943&4.959&\textbf{28.09}\\
\quad w/o QC &4.912&4.934&4.980&26.81\\\midrule
\multicolumn{5}{l}{\textit{Architecture ablation}}\\
\quad Single model &4.623&4.855&4.788&25.11\\
\quad w/o feedback (fixed pipeline) &4.762&4.892&4.836&25.96\\\bottomrule
\end{tabular*}\par\smallskip\begin{minipage}{\linewidth}\footnotesize Each variant uses 450 examples. Quality ratings are out of five. DC denotes domain comprehensiveness.\end{minipage}\end{table}
\textbf{Results and analysis.} Table~\ref{tab:ab} shows that removing any one of the four roles lowers all three data quality scores. Removing the Planner or the Generalizer also reduces domain comprehensiveness because the Planner identifies gaps in the dataset and the Generalizer creates new tasks to fill them. Removing QC or the Optimizer mainly affects data quality and has little effect on domain comprehensiveness, suggesting that these two roles primarily inspect and revise individual examples after a task has been selected.

Both architecture ablations also reduce data quality and domain comprehensiveness. As discussed in Section~\ref{sec:intro}, a single LLM must plan tasks across domains while checking the accuracy and local usage of each answer. Attending to one of these objectives can distract it from the other. The fixed pipeline retains the four roles, but agents cannot collaborate with each other through feedback loops. An issue found during inspection therefore cannot trigger another revision, and gaps observed in the growing dataset cannot guide the next round of planning, thereby reducing overall quality and comprehensiveness.

\textbf{A case study on feedback loops.} The single-pass pipeline lets us examine what happens when feedback loops are disabled and a draft that fails inspection cannot be sent back for revision. QC flagged 51 of 450 drafts, including incorrect answers and tasks that relied on English conventions. Using the five-point content rubric from Section~\ref{sec:quality}, the same judge LLM gave the flagged drafts a mean score of 4.04, compared with 4.85 for drafts that passed. The Indonesian correspondence task in Algorithm~\ref{alg:synthesis} illustrates how feedback helps correct such drafts. After the Optimizer corrected a claim about forms of address, QC found that the code still used a name from another locale. The Optimizer revised the name, and QC accepted the example on its third inspection, highlighting the importance of feedbacks and collaborations between agents.

\subsection{RQ6: Data Quality Across Agent Backbone Models}
\textbf{Evaluation setup.} To test whether the quality gain over Direct depends on the agent backbone, we repeat the Qwen comparison from RQ1 with GLM-5.1~\cite{glm51} (Table~\ref{tab:backbones}). Within each comparison, the same model generates examples in one call for Direct or serves in all four M-Claw roles. The judge LLM rates all examples on the three RQ1 criteria with the method hidden.

\begin{table}[t]\centering\footnotesize
\caption{Training data quality across agent backbone models.}\label{tab:backbones}
\setlength{\tabcolsep}{4pt}\begin{tabular}{lrrrrr}\toprule Backbone & Direct & \textbf{M-Claw} & Content & Lang. & Localiz.\\\midrule
Qwen 3.7 Plus~\cite{qwen37plus} & 4.830 & \textbf{4.952} & +.147 & +.136 & +.081\\
GLM-5.1~\cite{glm51} & 4.924 & \textbf{4.994} & +.082 & +.090 & +.038\\\bottomrule
\end{tabular}
\par\smallskip\begin{minipage}{\linewidth}\footnotesize Direct and M-Claw average the three five-point ratings. The last three columns give the M-Claw gain over Direct in points.\end{minipage}
\end{table}

\begin{figure}[t]\centering
\includegraphics[width=.96\columnwidth]{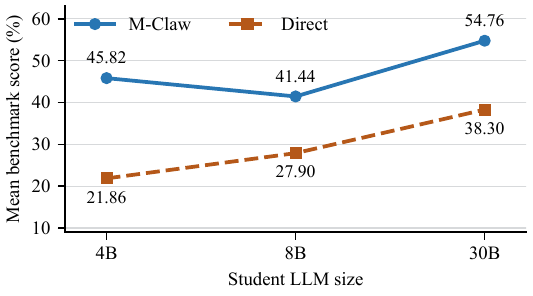}
\caption{Average downstream performances with varying sizes of student LLM.}\label{fig:student-scaling}
\end{figure}

\textbf{Results and analysis.} Both agent backbones produce higher-quality data with M-Claw than with Direct (Table~\ref{tab:backbones}). What improves most depends on the backbone: Qwen gains most in content, whereas GLM gains most in language and translation. The same inspection and revision criteria can therefore benefit different aspects of the generated examples across backbones.

\subsection{RQ7: Benefit of M-Claw Across Student LLM Sizes}\label{sec:student-scaling}
\textbf{Evaluation setup.} We next hold the M-Claw and Direct datasets fixed and vary the student LLM that learns from them. We fine-tune 4B, 8B and 30B models on each dataset for six epochs and report the average performance of each student across the four benchmarks (Fig.~\ref{fig:student-scaling}).

\textbf{Results and analysis.} Both training datasets yield their highest four-benchmark mean with the 30B student (Fig.~\ref{fig:student-scaling}). M-Claw leads at all three sizes, and its advantage is largest at 4B, where the gap reaches 23.96 percentage points. A smaller student may have less prior knowledge of each language to draw on when a translated instruction and its answer disagree, making it more sensitive to such errors during fine-tuning. This makes data quality especially relevant for mobile applications, where memory limits favor smaller student LLMs.

\section{Threats to Validity}
\textbf{(1) Errors in synthesized data.} The synthesized data may still contain erorrs. However, thourgh iterative checking by QC and revising by Optimizer, M-Claw has relieved this pain point: language experts gave M-Claw the highest mean localization rating among the three datasets (Table~\ref{tab:human-record}).

\textbf{(2) Choice of models.} Gains may depend on which model synthesizes the data or which student learns from it. However, we varied each separately. With the same backbone in both methods, M-Claw produced higher-quality data than Direct on both backbones tested (Table~\ref{tab:backbones}). Its advantage in mean downstream performance also held across different students (Fig.~\ref{fig:student-scaling}).

\textbf{(3) Taxonomy coverage.} The domain coverage can still miss some topics. Even so, a student can draw on cultural knowledge acquired during pretraining if it learns how to use that knowledge in context. The four agents therefore construct and refine cases that require the student to reason about each selected practice. The resulting student led the external baselines on SAGE and NormAD, whose social scenarios span 75 countries (Table~\ref{tab:downstream}).

\section{Conclusion}
In this paper, we presented M-Claw to address the trade-off between volume and quality in multilingual instruction synthesis. Its four agents use one feedback loop to repair and recheck flawed examples and another to steer new batches toward skills missing in each language. Future work includes low-resource languages, regional variation, and task selection guided by student errors. 

\section*{Acknowledgment}
We used generated AI to help polish portions of the text and generate figure elements.


\begin{thebibliography}{10}
\bibitem{aya} S. Singh et al., ``Aya Dataset: An Open-Access Collection for Multilingual Instruction Tuning,'' ACL, 2024.
\bibitem{midb} Y. Liu et al., ``MIDB: Multilingual Instruction Data Booster for Enhancing Cultural Equality in Multilingual Instruction Synthesis,'' AAAI, 2026, doi:10.1609/aaai.v40i45.41241.
\bibitem{mdaq} C. Zhao et al., ``M-DaQ: Retrieving Samples with Multilingual Diversity and Quality for Instruction Fine-Tuning Datasets,'' arXiv:2509.15549.
\bibitem{coach} Y. Liu et al., ``CoachLM: Automatic Instruction Revisions Improve the Data Quality in LLM Instruction Tuning,'' ICDE, 2024.
\bibitem{mtbench} L. Zheng et al., ``Judging LLM-as-a-Judge with MT-Bench and Chatbot Arena,'' NeurIPS, 2023.
\bibitem{sage} S. Guo et al., ``Do Large Language Models Truly Understand Cross-cultural Differences?'' arXiv:2512.07075.
\bibitem{normad} A. Rao et al., ``NormAd: A Framework for Measuring the Cultural Adaptability of Large Language Models,'' NAACL, 2025.
\bibitem{bactrian} H. Li et al., ``Bactrian-X: Multilingual Replicable Instruction-Following Models with Low-Rank Adaptation,'' arXiv:2305.15011.
\bibitem{gaoyao} Y. Liu et al., ``The GaoYao Benchmark: A Comprehensive Framework for Evaluating Multilingual and Multicultural Abilities of Large Language Models,'' ACL, 2026, pp. 21364--21384, doi:10.18653/v1/2026.acl-long.977.
\bibitem{anchor} C. Liu et al., ``Beyond Scores and Rankings: Diagnostic Fidelity for Efficient Multilingual Evaluation,'' arXiv:2611.40346, 2026.
\bibitem{selfinstruct} Y. Wang et al., ``Self-Instruct: Aligning Language Models with Self-Generated Instructions,'' ACL, 2023, doi:10.18653/v1/2023.acl-long.754.
\bibitem{cmining} P. Zeng et al., ``C-Mining: Unsupervised Discovery of Seeds for Cultural Data Synthesis via Geometric Misalignment,'' arXiv:2604.15675, 2026.
\bibitem{alpaca} R. Taori et al., \emph{Stanford Alpaca}, project repository, 2023. \texttt{github.com/}\allowbreak\texttt{tatsu-lab/}\allowbreak\texttt{stanford\_alpaca}.
\bibitem{alpacaclean} ``Cleaned Alpaca Dataset,'' 2023. \texttt{github.com/}\allowbreak\texttt{gururise/}\allowbreak\texttt{AlpacaDataCleaned}.
\bibitem{car} Y. Ge et al., ``Clustering and Ranking: Diversity-preserved Instruction Selection through Expert-aligned Quality Estimation,'' EMNLP, 2024, pp. 464--478, doi:10.18653/v1/2024.emnlp-main.28.
\bibitem{made} Y. Liu et al., ``MADE: Beyond Scoring via a Multilingual Agentic Diagnosing Engine for Fine-Grained Evaluation Insights,'' arXiv:2606.07020, 2026.
\bibitem{msqe} Y. Liu et al., ``M-SQE: Multilingual Skill Quality Estimation for Enhancing Language Equality in Agentic Skill Use,'' arXiv:2609.18445, 2026.
\bibitem{dolly} M. Conover et al., ``Free Dolly: Introducing the World's First Truly Open Instruction-Tuned LLM,'' 2023.
\bibitem{qwen37plus} Alibaba Cloud, ``Qwen3.7-Plus,'' Alibaba Cloud Model Studio, 2026. [Online]. Available: \url{https://www.alibabacloud.com/help/en/model-studio/qwen3-7-plus}
\bibitem{glm51} Z.ai, ``GLM-5.1,'' model card, 2026. [Online]. Available: \url{https://huggingface.co/zai-org/GLM-5.1}
\bibitem{alpacaeval} X. Li et al., ``AlpacaEval: An Automatic Evaluator of Instruction-following Models,'' 2023. \url{https://github.com/tatsu-lab/alpaca_eval}
\bibitem{qwen4binstruct} Qwen Team, ``Qwen3-4B-Instruct-2507,'' model card, 2025. \url{https://huggingface.co/Qwen/Qwen3-4B-Instruct-2507}
\end{thebibliography}
\end{document}